%% file: ICCE.tex
\documentclass[conference]{IEEEtran} 

\usepackage{preamble}
\usepackage[table]{xcolor}

\begin{document}

\input{sections/titleAbstract}

\input{sections/introduction}

\input{sections/related_work}

\input{sections/methodology}
   
 \input{sections/proposed_neuro_symbolic_framework}

\input{sections/evaluation}

\input{sections/conclusion}

\bibliographystyle{IEEEtran}
\bibliography{bibfile}

\end{document}

%% file: sections/titleAbstract.tex
\title{A Neuro-Symbolic Temporal Reasoning Framework for Multivariate Healthcare Time-Series Data}

\author{\IEEEauthorblockN{Hugues Leger}
\IEEEauthorblockA{Department of Computer Science \\
University of Cincinnati\\
Cincinnati, OH, USA\\
legerhs@mail.uc.edu}
\and
\IEEEauthorblockN{Giovani R. Abuaitah}
\IEEEauthorblockA{Department of Computer Science \\
University of Cincinnati\\
Cincinnati, OH, USA\\
abuaitgi@ucmail.uc.edu}
}

\maketitle

\input{sections/abstract}


%% file: sections/abstract.tex
\begin{abstract} 
Anomaly detection identifies abnormal patterns in healthcare time series data but often lacks patient-specific context, explainability, and explicit temporal reasoning. To address these challenges, we propose an integrated framework combining a neural network model based on a Bidirectional Long Short-Term Memory (BiLSTM) autoencoder to detect anomalies, patient-specific thresholds that adapt anomaly decisions to individual patients, Integrated Gradients (IG) to identify features that influence neural model predictions the most, and symbolic physiological and temporal reasoning that applies physiological rules to characterize anomalies, evaluates their persistence over time, and supports the identification of potential medical events. We evaluate the framework using MIMIC-IV v3.1 ICU data. Results show that patient-specific thresholds reduce neurally detected anomalies by 14.1\%, and neural feature attributions agree with rule-based physiological evidence in at least 96.27\% of cases. The framework ultimately qualifies 83.58\% of identified patient-specific neural anomaly candidates as potential medical events.
\end{abstract}

%% file: sections/introduction.tex
\section{Introduction}
\label{intro}
Accurate physiological data are essential for patient monitoring in critical care, remote monitoring, and Medical Internet of Things (MIoT) environments. Clinicians rely on continuous vital sign measurements to assess patient status and recognize deterioration \cite{kotamarthyContinuousPatientMonitoring2025}. However, abnormal observations may reflect sensor faults, noise, or genuine physiological changes \cite{abououfExplainableAIEvent2024}. Distinguishing these abnormalities remains challenging because false alerts can contribute to alarm fatigue, while missed changes may delay clinical intervention \cite{drewInsightsProblemAlarm2014}. Machine learning and deep learning models can detect unusual patterns in multivariate physiological time-series, but detection alone does not establish their clinical significance. For instance, spotting abnormal vital signs in a patient does not tell doctors what is wrong or how the patient's condition is unfolding. Explainable Artificial Intelligence (XAI) can identify physiological variables influencing a  model behavior \cite{lisboaComingAgeInterpretable2023}, yet feature attribution alone does not establish whether an anomaly is consistent with physiological knowledge or how abnormal findings relate across time. We address these limitations by proposing a neuro-symbolic temporal reasoning framework that integrates coordinated neural detection, domain specific reasoning supported by neuro-symbolic AI (NSAI), temporal analysis, and interpretable evidence. The unified XAI--NSAI analytical framework in \cite{legerUnifiedXAINSAI2026} establishes five dimensions to guide the design of trustworthy anomaly detection systems for IoT. Our proposed framework closely follows these five design dimensions to incorporate a pipeline-based feedback-aware architecture that supports local inference and reasoning on resource-constrained bedside MIoT edge devices. Although the proposed framework was not deployed or tested on physical hardware in this study, we proved its effectiveness by implementing its aforementioned mechanisms, and conducting experimental evaluation using real-world MIMIC-IV \cite{ johnsonMIMICIVFreelyAccessible2023} ICU data.

%% file: sections/related_work.tex
\section{Related Work and Positioning}
\label{sec:related_work}

Prior studies have applied statistical and learning-based methods to identify abnormal physiological patterns. Abououf et al. \cite{abououfExplainableAIEvent2024} combine autoencoder-based anomaly detection, KernelSHAP feature attribution, and learned event classification for MIoT monitoring. Temporal monitoring introduces a related trade-off: persistence requirements may suppress transient alerts but delay recognition of critical conditions \cite{ mcgrathUnderstandingAlarmProblem2022}. 

Recent neuro-symbolic healthcare studies integrate neural learning with clinical knowledge and reasoning. De Santis et al.\cite{desantisNeurosymbolicArtificialIntelligence2026} combine Logic Tensor Networks with clinical knowledge for explainable sepsis mortality prediction. Tao et al. \cite{taoDelphiNeuroSymbolicFramework2026} integrate patient-specific causal representations, symbolic constraints, and reinforcement learning for interpretable treatment recommendation. Although both demonstrate neuro-symbolic integration, their primary tasks differ from physiological anomaly detection and temporal event characterization. 

Unlike these prediction- and recommendation-oriented approaches, our framework retains separately traceable neural and symbolic evidence, distinguishes hourly physiological persistence from multi-window neural anomaly episodes, and compares these evidence sources to support interpretable characterization of anomalies and medical-event candidates.

%% file: sections/methodology.tex
\section{Methodology}
\label{sec:methodology}

We adopted a framework design and empirical evaluation methodology informed by prior research on physiological anomaly detection, personalized monitoring, XAI, and NSAI \cite{desantisNeurosymbolicArtificialIntelligence2026}.

\subsection{Identification of Framework Requirements}

We examined the capabilities and limitations of existing approaches to establish the framework's design requirements. Particular emphasis was placed on preserving independently derived neural and symbolic evidence, distinguishing transient physiological abnormalities from persistent patterns, and integrating complementary evidence into traceable explanations. These principles guided the architecture presented in Section~\ref{sec:proposed_framework}.

\subsection{Evaluation Strategy}

We evaluate the framework using MIMIC-IV v3.1 intensive care data, with subject-disjoint training, validation, and test partitions. Following research-question-driven evaluation approaches in prior anomaly detection and explainable AI studies \cite{panahiAnomalyEvaluation2026}, we organize the experiments around five research questions (see Table~\ref{tab:rq_pipeline}). Because comprehensive clinician-reviewed event labels were unavailable, the primary evaluation examined computational behavior and XAI-NSAI cross-layer consistency rather than clinical diagnostic accuracy. A complementary controlled evaluation introduced predefined physiological abnormalities into held-out windows of observed patient data, while retaining the corresponding original, unmodified windows as controls. This experiment assessed neural response, anomaly candidate selection, and symbolic--temporal rule agreement using synthetic labels.

%% file: sections/proposed_neuro_symbolic_framework.tex
\section{Proposed Framework}
\label{sec:proposed_framework} 
\begin{figure}[t]
	\centering
	\includegraphics[width=0.50\textwidth]{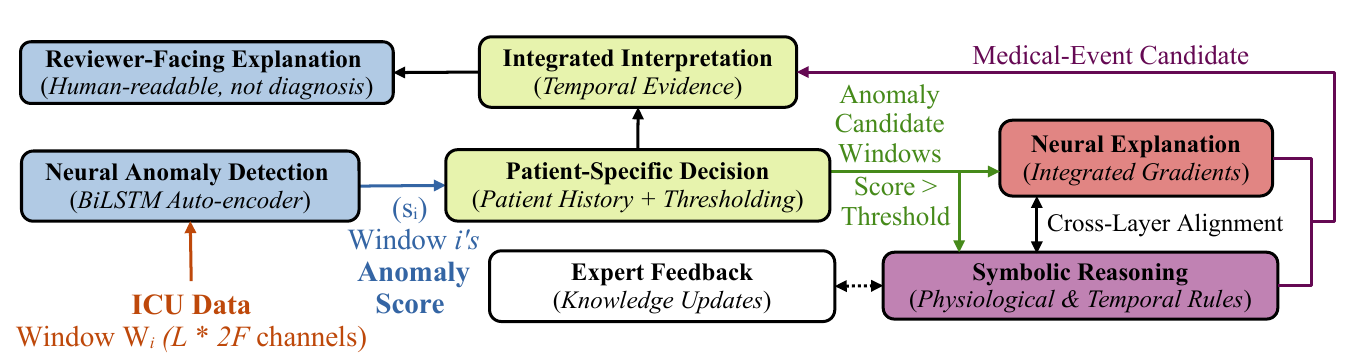}
	\caption{Operational architecture and flow of proposed framework}
	\label{fig:proposed_framework_architecture}
	\vspace{-8pt}
\end{figure}

This paper proposes a neuro-symbolic temporal reasoning framework for detecting anomalies and potential medical events. Figure~\ref{fig:proposed_framework_architecture} presents a high-level overview of the proposed framework's operational architecture and workflow. 

\subsection{Neural Anomaly Detection}
The neural phase employs a bidirectional long short-term memory (BiLSTM) autoencoder to reconstruct physiological time-series windows and identify anomalous patterns through reconstruction error.

\subsubsection{Input Data Sampling}
As Figure~\ref{fig:overlapping_windows} illustrates, we consider an MIoT monitoring setting in which the values of $F$ physiological features $v_1,\ldots,v_F$ are recorded or derived over time for a patient. At each time point $t$, sampled at intervals of $\Delta$ time units, an observation $o_t$ comprises available feature values $x_{t,1}, x_{t,2}, \ldots, x_{t,F}$ (e.g., heart rate, blood pressure, respiratory rate, and oxygen saturation (SpO$_2$)). 

\subsubsection{Imputed Feature Values}
\begin{figure}[t]
	\centering
	\includegraphics[width=0.50\textwidth]{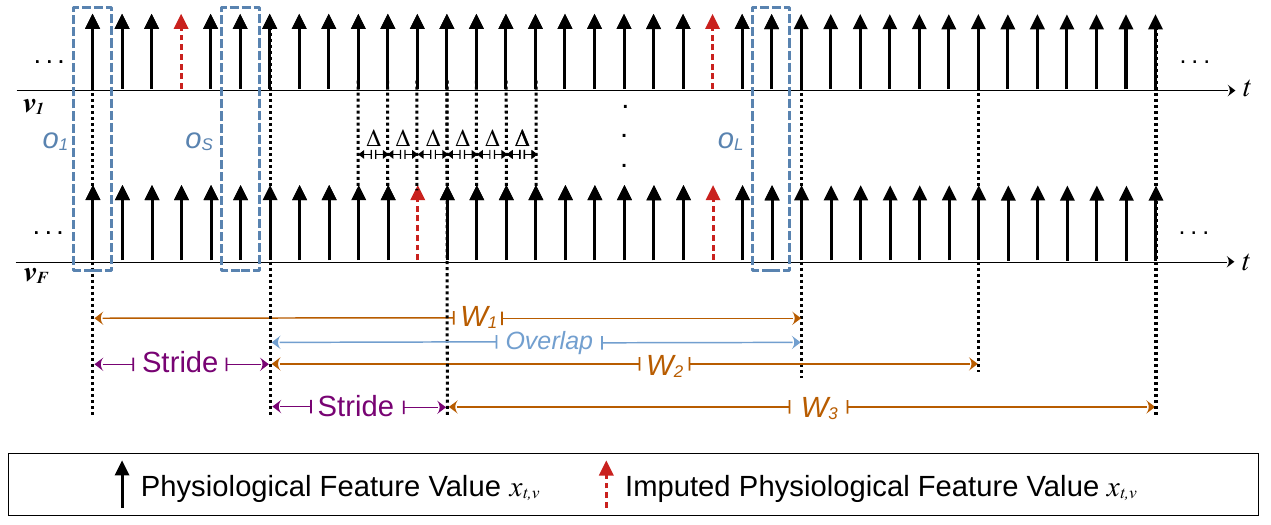}
	\caption{Illustration of sliding-window construction from
		physiological observations, each comprising values for $F$ features.
	}
	\label{fig:overlapping_windows}
	\vspace{-12pt}
\end{figure}

Since the BiLSTM model operates on numerical sequences, missing feature values are imputed before being provided as inputs. When a physiological feature has no recorded value at a given sampling time point $t$, its value is treated as missing and replaced by the corresponding feature's median computed from the training set. For example, assuming $\Delta=$ 1 hour, if SpO$_2$ is recorded at 10:00AM and 12:00PM but is missing at 11:00AM, the missing SpO$_2$ value at 11:00AM is imputed using the training-set median rather than treated as an actual measurement. Median imputation avoids introducing raw zeros that may be physiologically implausible; it does not, however, eliminate imputation bias.  Figure~\ref{fig:overlapping_windows} shows few imputed feature values over time. Note that a single observation $o_t$ may contain one or more missing/imputed feature values. 

\subsubsection{Standardizing Feature Values} 
The physiological feature values, including imputed values, are further standardized to account for differences in numerical scales across features and support stable optimization of the BiLSTM autoencoder. Standardization parameters are estimated from the training data and applied unchanged to the validation and test data. 
\subsubsection{Observation Masks} 
To enable the BiLSTM autoencoder to distinguish originally observed physiological values from imputed values, a binary observation mask $m_{t,v}\in\{0,1\}$ is associated with each physiological feature $v$, with $1$ indicating an originally observed value, and $0$ indicating a missing or imputed value at time $t$. For instance, the imputed value at 11:00AM has an observation mask of $0$. This prevents the imputed value from being treated as an originally observed measurement when computing reconstruction scores or applying physiological rules. Masks remain binary and are not standardized. 

\subsubsection{Sliding Window construction}
The observation time series are segmented into overlapping windows $W_i$, each containing $L$ observations, sampled at intervals of $\Delta$ time units. Each window
represents $\Delta \times L$ time units of sampled data, and comprises $F$ physiological channels and $F$ corresponding observation-mask channels, yielding a total of $L\times 2F$ inputs which are fed into the BiLSTM autoencoder. Consecutive input windows advance by $S$ sampling steps, corresponding to a stride of $\Delta \times S$ time units, and overlap by $L-S$ observations ($0<S\leq L$). The window and stride parameters balance historical context, frequency of assessment, and redundant computation. Repeated decisions from overlapping windows do not by themselves demonstrate continuous physiological deterioration.

\subsubsection{Anomaly Score Calculation}
A trained BiLSTM autoencoder reconstructs each input window $W_i$. Its observation-aware anomaly score $s_i$ averages squared reconstruction error over originally observed physiological positions:
\begin{equation}
	s_i=\frac{\sum_{t=1}^{L}\sum_{v=1}^{F}
		m_{i,t,v}(x_{i,t,v}-\hat{x}_{i,t,v})^2}
	{\sum_{t=1}^{L}\sum_{v=1}^{F}m_{i,t,v}},
	\label{eq:framework_anomaly_score}
\end{equation}
where $i$ indexes a window, $t$ a sampling position, and $v$ a physiological feature; $x_{i,t,v}$ and $\hat{x}_{i,t,v}$ are the preprocessed input and reconstruction. The mask $m_{i,t,v}\in\{0,1\}$ selects originally observed measurements. Neither imputed positions nor mask-channel reconstruction errors enter the score numerator or denominator; scoring requires at least one observed physiological position.

\subsection{Patient-Specific Decision Making}

\begin{figure}[h]
	\centering
	\includegraphics[width=0.49\textwidth]{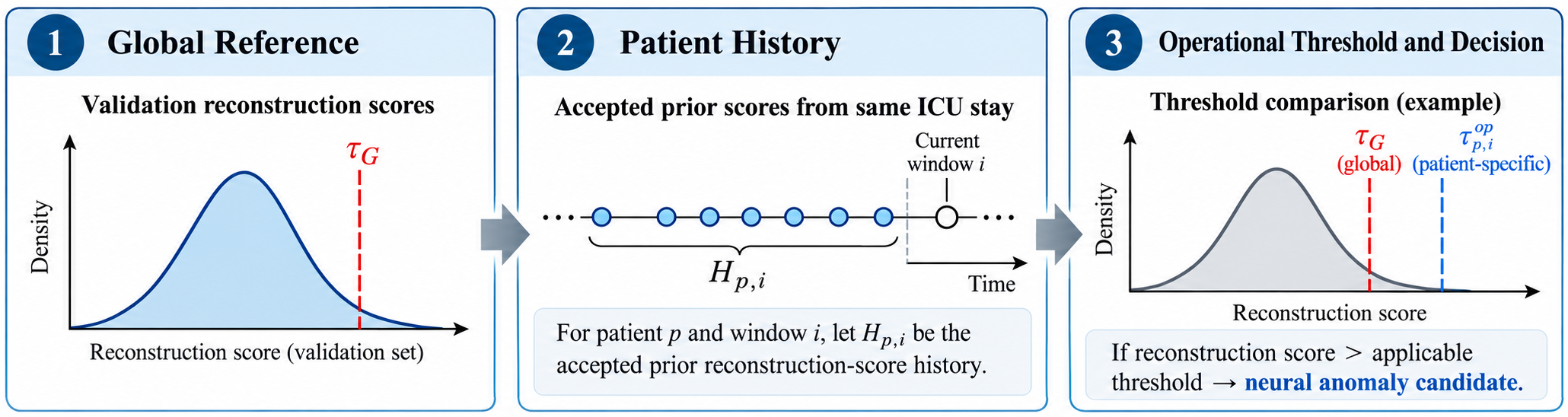}
	\caption{Global and patient-specific anomaly thresholding.
		}
	\label{fig:global_patient_thresholding}
	\vspace{-8pt}
\end{figure}

We propose a thresholding policy that combines robust statistical estimation, validation-based calibration, and shrinkage based on patient history.
Previous studies support robust anomaly score thresholding and patient adapted monitoring \cite{bijlaniUnsupervised2022}. Our approach enables patient-specific anomaly decisions without retraining the shared neural model. Figure~\ref{fig:global_patient_thresholding} illustrates the global-reference, patient-history, and operational-decision stages. A global quantile $q_G$, shrinkage constant $\lambda$, and minimum accepted-history size $n_{\min}$ are design choices specified in Section~\ref{sec:discussion}. A threshold multiplier $c_G$ is calculated from validation statistics.

For patient $p$ and window $i$, let $H_{p,i}$ contain previously accepted reconstruction scores from the same ICU stay, excluding the current and future windows. We estimate the patient's typical score using $m_{p,i}=\operatorname{median}(H_{p,i})$ and its variability using the scaled median absolute deviation (MAD): $
	r_{p,i}=1.4826\,
	\operatorname{median}_{s\in H_{p,i}}
	|s-m_{p,i}|
$. The median and MAD are less sensitive to outliers than the mean and standard deviation, respectively, providing robust estimates of the center and variability of patient-specific reconstruction scores. This is particularly relevant to healthcare time-series, where extreme observations may arise from measurement errors or rare physiological events. The factor $1.4826\approx1/\Phi^{-1}(0.75)$ provides a normal-consistent scale estimate, where $\Phi^{-1}$ is the standard normal quantile function~\cite{leysDetectingOutliers2013}. We calibrate the threshold multiplier using the frozen validation reconstruction scores: $c_G=(\tau_G-m_G)/r_G$, $ \tau_G=Q_{q_G}(\mathcal S_{\mathrm{val}})$. Here, $m_G$ and $r_G$ are the validation-score median and scaled MAD, respectively, while $\tau_G$ is the global threshold computed at the selected validation-score quantile $q_G$; $\mathcal S_{\mathrm{val}}$ denotes validation reconstruction scores. The multiplier expresses the global threshold's distance above the validation median in robust scale units. The same multiplier is applied to each patient's historical statistics to obtain the local threshold $\widetilde{\tau}_{p,i}=m_{p,i}+c_G r_{p,i}$.

To limit the influence of short patient histories, we apply a shrinkage weight $w_{p,i}=n_{p,i}/(n_{p,i}+\lambda)$, where $n_{p,i}=|H_{p,i}|$, which gradually increases the influence of the patient-specific estimate as accepted history accumulates. The operational threshold is
\begin{equation}
	\tau_{p,i}^{\mathrm{op}}=
	\begin{cases}
		\tau_G, & n_{p,i}<n_{\min},\\
		(1-w_{p,i})\tau_G+
		w_{p,i}\widetilde{\tau}_{p,i},
		& n_{p,i}\geq n_{\min}.
	\end{cases}
	\label{eq:framework_patient_threshold}
\end{equation}

As accepted history accumulates, the operational threshold gradually shifts toward the patient-specific estimate. A reconstruction score exceeding the applicable threshold identifies a neural anomaly candidate, not a confirmed medical event. Candidate windows are excluded from subsequent baseline updates, and history resets at each ICU stay.

\input{tables/symbolic_rules}

\subsection{Physiological and Temporal Reasoning}

For patient-specific neural candidates, the symbolic layer evaluates originally observed measurements against a versioned atomic-rule registry $\mathcal R$ and a higher-order pattern registry $\mathcal P$. In the evaluated instantiation, these registries contain SR01--SR11 and SP01--SP07, respectively; their fixed clinical-screening definitions appear in Table~\ref{tab:symbolic_rules}. Let $h_{\mathrm{ord}}$ be the minimum number of consecutive observed sampling positions needed to confirm an ordinary atomic abnormality; its evaluated setting is reported in Section~\ref{sec:discussion}. Missing or imputed measurements do not establish confirmation. Predefined critical thresholds may confirm a corresponding atomic rule from a single originally observed measurement. This critical bypass affects atomic rule confirmation only; it neither creates a neural anomaly candidate nor changes neural episode membership.

Separately, consecutive patient-specific candidate windows in the same ICU stay form neural episodes. Let $e_{\min}$ denote the minimum number of consecutive candidate windows defining a persistent episode, and let $\operatorname{Persist}_{e_{\min}}(i)$ indicate persistent episode membership. The chosen $e_{\min}$ and the stride's sampling step count $S$ are experimental design settings. For the retrospective supplementary medical-event candidacy policy, a neural candidate window qualifies when it belongs to a persistent episode and has confirmed atomic-rule support in at least $d_{\min}$ distinct physiological features:
\begin{equation}
	M_i^{\mathcal R}=\mathbb I\!\left[
	\operatorname{Persist}_{e_{\min}}(i)=1
	\;\land\;
	|\mathcal F_i^{\mathcal R}|\geq d_{\min}
	\right].
	\label{eq:framework_event_candidate}
\end{equation}
Here $\mathcal F_i^{\mathcal R}$ is the set of distinct physiological features with confirmed atomic-rule support in candidate window $i$; multiple rules on the same feature count once. For the retrospective medical-event candidate definition, we specify $e_{\min}=2$ consecutive candidate windows and $d_{\min}=2$ distinct features; these values define the stated qualification criterion rather than a model-tuning choice. An episode qualifies when at least one constituent window satisfies both conditions. Higher-order patterns provide physiological context but are not qualification gates. These are computational medical-event candidates, not clinically confirmed events.

\subsection{Cross-Layer Alignment and Explanation}

Integrated Gradients (IG) attributes the observation-aware reconstruction score to the physiological input features. The implemented explanation method uses a zero-valued standardized physiological reference (with unit-valued reference mask channels), holds each candidate's original scoring mask fixed, and integrates gradients using $J$ trapezoidal intervals. $J$ is a numerical-integration design parameter. Absolute physiological attributions are aggregated across the $L$ observations to rank the $F$ physiological features. Symbolic feature support is derived independently from originally observed measurements through the atomic-rule registry $\mathcal R$.

For candidate window $i$, let $\operatorname{TopK}_i^{\mathrm{IG}}$ denote its $K$ highest-ranked physiological features; $K$ is an evaluation choice. Top-$K$ feature alignment is defined as $A_i^{(K)}=\mathbb{I}\!\left[
	\operatorname{TopK}_i^{\mathrm{IG}}
	\cap\mathcal{F}_i^{\mathcal R}
	\ne\varnothing\right]$, where $\quad 1\le K\le F$.
Thus, alignment records agreement in feature identity, not physiological causality or clinical validity. For example, suppose the neural detector flags a physiological observation window and IG identifies oxygen saturation (SpO$_2$) as the feature contributing most to its anomaly score. If two originally observed SpO$_2$ readings in consecutive hours are 90\%, rule SR07 independently confirms low oxygen saturation (hypoxemia; ordinary threshold $<92\%$). Because the model and the rule both point to SpO$_2$, the window has rank-1 alignment. If IG instead ranks SpO$_2$ second or third, it has Top-3 alignment but not rank-1 alignment (the evaluated choices of $K$ are specified in Section~\ref{sec:discussion}). This lets an expert see both what influenced the model and which physiological rule was satisfied; agreement alone neither establishes a diagnosis nor satisfies the separate episode-persistence and multi-feature candidate-qualification criteria. The framework combines scores, both threshold decisions, attribution ranks, atomic and higher-order conditions, episode status, alignment, and configuration provenance into auditable, expert-oriented explanations.

%% file: tables/symbolic_rules.tex
\begin{table}[t]
\centering
\caption{Frozen symbolic knowledge: atomic rules (SR01--SR11) and higher-order physiological patterns (SP01--SP07)\cite{RCP2017NEWS2, Whelton2018Hypertension}.}
\label{tab:symbolic_rules}
\footnotesize
\setlength{\tabcolsep}{3pt}
\renewcommand{\arraystretch}{1.06}
\begin{tabular}{
				|>{\fontsize{7}{7}\selectfont\RaggedRight\arraybackslash}p{0.065\columnwidth}|
		>{\fontsize{7}{7}\selectfont\RaggedRight\arraybackslash}p{0.30\columnwidth}|
		>{\fontsize{7}{7}\selectfont\RaggedRight\arraybackslash}p{0.28\columnwidth}|
				>{\fontsize{7}{7}\selectfont\RaggedRight\arraybackslash}p{0.26\columnwidth}|
		}
\hline
        \rowcolor{gray!25}
\textbf{ID} & \textbf{Physiological screen / pattern} & \textbf{Ordinary criterion or required composition} & \textbf{Critical criterion}\\
\hline
SR01 & Tachycardia & HR $>100$ bpm & HR $\ge150$ bpm \\
\hline
SR02 & Bradycardia & HR $<60$ bpm & HR $<50$ bpm \\
\hline
SR03 & Systolic hypertension & SBP $\ge140$ mmHg & SBP $>180$ mmHg \\
\hline
SR04 & Systolic hypotension & SBP $<90$ mmHg & None \\
\hline
SR05 & Tachypnea & RESP $>20$/min & RESP $\ge25$/min \\
\hline
SR06 & Bradypnea & RESP $<12$/min & RESP $\le8$/min \\
\hline
SR07 & Hypoxemia & SpO$_2$ $<92\%$ & SpO$_2$ $\le88\%$ \\
\hline
SR08 & Narrow pulse pressure & PP $<0.25\,\mathrm{SBP}$ & None \\
\hline
SR09 & Wide pulse pressure & PP $>100$ mmHg & None \\
\hline
SR10 & Diastolic hypertension & DBP $\ge90$ mmHg & DBP $>120$ mmHg \\
\hline
SR11 & Low diastolic pressure & DBP $<60$ mmHg & None \\
\hline\hline
SP01 & Respiratory compromise & SR07 $\land$ (SR05 $\lor$ SR06) & --- \\
\hline
SP02 & Hemodynamic instability & (SR04 $\lor$ SR03) $\land$ (SR01 $\lor$ SR02) & --- \\
\hline
SP03 & Shock-like physiology & SR04 $\land$ (SR01 $\lor$ SR08) & --- \\
\hline
SP04 & Hypertensive stress & SR03 $\land$ (SR01 $\lor$ SR09) & --- \\
\hline
SP05 & Cardiorespiratory derangement & (SR01 $\lor$ SR02) $\land$ (SR05 $\lor$ SR06 $\lor$ SR07) & --- \\
\hline
SP06 & Multivital critical pattern & Critical evidence in $\ge2$ distinct domains\textsuperscript{a} & --- \\
\hline
SP07 & Pulmonary-embolism-like physiology & SR01 $\land$ SR05 $\land$ SR07 & --- \\
\hline
\end{tabular}
\vspace{-12pt}
\end{table}

%% file: sections/evaluation.tex
\section{Experimental Results and Discussion}
\label{sec:discussion}

The proposed framework is parameterized to separate its general decision mechanisms from the configuration evaluated here. Table~\ref{tab:experimental_design_parameters} summarizes the frozen design choices and validation-derived calibration values.  The experimental configuration balances temporal context, computational efficiency, robust personalization, and reproducibility. Hourly resampling provides a consistent representation of irregular ICU measurements, while 24-hour windows capture multivariate physiological patterns over longer periods. A six-hour stride enables repeated evaluation while reducing window overlap. 

The validation-derived P99 threshold provides a fixed population reference, and median--MAD statistics with history-dependent shrinkage support patient-specific decisions while limiting the influence of extreme scores and short histories. The temporal confirmation and medical-event candidate criteria establish explicit, reproducible decision rules. These choices define the evaluated configuration rather than an empirically optimal clinical operating point.

The framework is designed for deployment on a bedside MIoT edge device connected to ICU physiological monitors. Neural inference, patient-specific thresholding, and symbolic and temporal reasoning are intended to execute locally, while model updates, knowledge management, and governed expert feedback can be coordinated through hospital services. This design supports local physiological data processing without requiring continuous cloud connectivity.

\input{tables/experimental_design_parameters}

\input{tables/rq_pipeline}

\subsection{Integrated Framework Evaluation (RQ1--RQ5)}

We evaluated the frozen neuro-symbolic pipeline on 13,353 subject-held-out MIMIC-IV v3.1 ICU windows using the settings in Table~\ref{tab:experimental_design_parameters}. Table~\ref{tab:rq_pipeline} states the five research questions and summarizes their observed outcomes. The validation-derived global 99th-percentile reconstruction threshold selected 156 windows (RQ1). Patient-specific thresholds, applied to the same frozen BiLSTM scores, selected 134: 113 decisions were shared, 43 were global-only, and 21 were personalized-only (64 changed decisions; RQ2).

For RQ3, symbolic reasoning applied eleven atomic screening rules (SR01--SR11) and seven higher-order physiological patterns (SP01--SP07) to originally observed measurements. Table~\ref{tab:symbolic_rules} defines their criteria and composition. Ordinary atomic confirmation requires two consecutive observed hours; seven rules additionally permit an original-observation critical-threshold bypass. This bypass qualifies the \emph{atomic rule only}; it neither creates a neural candidate nor establishes neural episode persistence. Higher-order patterns combine confirmed atomic conditions within the same 24-hour window, without requiring same-hour concurrence. They supply non-gating physiological context, not diagnoses.

All 134 personalized candidates had confirmed atomic support; 128 matched at least one higher-order pattern. A \emph{neural episode} is a maximal run of candidate windows at consecutive six-hour evaluation positions within the same ICU stay. One-window episodes are isolated; those containing at least two candidate windows are persistent. We observed 57 episodes: 39 persistent (116 windows) and 18 isolated (18 windows). Because adjacent 24-hour windows overlap by 18 hours, episode persistence does not establish continuously abnormal physiology.

We additionally performed a \emph{retrospective supplementary} generic medical-event candidate qualification: a window qualified only when it belonged to a persistent neural episode \emph{and} at least two distinct physiological features had confirmed SR01--SR11 support. An episode qualified if at least one of its windows did. This identified 112 of the 116 persistent windows, distributed across 38 of the 39 persistent episodes. The four excluded windows belonged to one episode supported only by RESP. Of the 112 qualified windows, 111 (99.11\%) matched SP01--SP07; one retained qualification without a higher-order match. These are computational candidates, not clinically confirmed medical events.

Integrated Gradients (IG) and independently computed symbolic evidence aligned on the highest-ranked physiological feature for 129/134 candidates (96.27\%) and on one or more of the three highest-ranked features for 134/134 (100\%; RQ4). The framework generated 134 candidate and 57 episode explanation reports (RQ5). These are structural coverage and cross-layer consistency findings, not measures of diagnostic accuracy or clinician usefulness.

\subsection{Controlled Physiological Evaluation}

Using 389 held-out anchors, we evaluated 4,668 specified physiological interventions (six conditions under ordinary and critical specifications), with 389 unchanged matched controls. Table~\ref{tab:controlled_pipeline} separates score response, selection by the frozen neural thresholds, and symbolic/temporal agreement with intervention specifications.

\input{tables/controlled_pipeline}

Reconstruction error rose in 93.57\% of interventions, but global and personalized thresholds selected only 1.59\% and 1.56\%, respectively. Among 73 personalized-selected intervention scenarios, atomic and temporal rule evaluations matched their specifications in all cases and 67 had higher-order pattern support. Agreement with generated specifications is not clinical-event sensitivity. The controlled scenarios did not evaluate the final two-part qualification over consecutive neural episodes; independent symbolic agreement cannot restore interventions excluded by the neural candidate gate. A separate Gaussian perturbation analysis showed 83.56\% positive score responses but only 1.12\% global-threshold recall.

\subsection{Discussion, Limitations, and Future Work}

The results establish auditable integration of global and personalized neural selection, physiological reasoning, temporal episodes, IG--symbolic alignment, and evidence-based explanations. The retrospective 112-window, 38-episode finding follows the SR01--SR11-supported qualification policy in equation~\eqref{eq:framework_event_candidate}, but does not establish clinical detection accuracy.

Beyond the evaluated capabilities, the framework incorporates two important architectural properties: governed human-in-the-loop support and explainability by design. Expert feedback can support review of anomaly interpretations and controlled, versioned updates to physiological knowledge and decision policies as operational conditions evolve. Explainability is integrated throughout the workflow by combining neural feature attribution, symbolic and temporal reasoning, cross-layer alignment, and provenance-aware reporting. These provisions support traceability and potential adaptability, although automated adaptation and clinical explanation usefulness were not evaluated.

Several limitations remain. Symbolic qualification and SP01--SP07 characterization share atomic evidence and thus do not constitute independent clinical validation. Pulse pressure is derived from SBP and DBP, so distinct features need not represent independent physiological domains. Overlapping windows are not independent clinical events, and controlled intervention labels are not clinician-adjudicated outcomes. Neither physiological pattern matches nor IG agreement establish etiology, causality, or freedom from sensor artifacts. The low threshold-based sensitivity observed in the controlled evaluation also warrants further investigation.

Future work includes independently specified neural feature-level event support, critical-exception and threshold sensitivity analyses, sensor-artifact discrimination, and governed adaptation under environmental changes. Evaluation using independently time-labeled, clinician-adjudicated medical events, followed by external and prospective clinical validation, could establish the framework's detection reliability, explanation usefulness, and suitability as a foundation for healthcare decision-support systems.

%% file: tables/experimental_design_parameters.tex
\begin{table}[t]
\centering
\caption{Evaluated framework configuration.}
\label{tab:experimental_design_parameters}
\footnotesize
\setlength{\tabcolsep}{3pt}
\renewcommand{\arraystretch}{1.08}
\begin{tabular}{
		|>{\fontsize{7}{7}\selectfont\RaggedRight\arraybackslash}p{0.14\columnwidth}|
		>{\fontsize{7}{7}\selectfont\RaggedRight\arraybackslash}p{0.80\columnwidth}|
}
\hline
\rowcolor{gray!25}
\textbf{Param(s)} & \textbf{Evaluated choice or calibration} \\
\hline
$F$, input channels & Six features (HR, SBP, DBP, RESP, SpO$_2$, PP$=$SBP$-$DBP); six observation masks ($2F=12$ channels). \\
\hline
$\Delta$, $L$, $S$ & Hourly sampling ($\Delta=1$ h); $L=24$ observations; $S=6$ sampling steps (6-hour stride, 18-hour overlap). \\
\hline
$q_G$, $\tau_G$ & Validation quantile $q_G=0.99$; $\tau_G=1.7641761303$. \\
\hline
$c_G$ & Validation-calibrated robust multiplier $6.1725643508$ (derived, not independently tuned). \\
\hline
$\lambda$, $n_{\min}$ & Shrinkage $\lambda=24$ accepted windows; cold-start minimum $n_{\min}=4$. \\
\hline
$h_{\mathrm{ord}}$, critical rule & Ordinary confirmation: two consecutive originally observed hours; predefined critical rules: one observed measurement. \\
\hline
$\mathcal R$, $\mathcal P$ & Atomic rules SR01--SR11; higher-order patterns SP01--SP07 (Table~\ref{tab:symbolic_rules}). \\
\hline
$e_{\min}$, $d_{\min}$ & Persistent neural episode: $e_{\min}=2$ consecutive candidate windows; retrospective event candidacy: $d_{\min}=2$ distinct SR-confirmed features. \\
\hline
$J$, $K$ & IG integration: $J=64$ trapezoidal intervals; alignment at $K\in\{1,3\}$. \\
\hline
\end{tabular}
\vspace{-12pt}
\end{table}

%% file: tables/rq_pipeline.tex
\begin{table*}[t]
\centering
\caption{Research questions and verified integrated-framework outcomes on held-out ICU data.}
\label{tab:rq_pipeline}
\footnotesize
\setlength{\tabcolsep}{3pt}
\renewcommand{\arraystretch}{1.10}
\begin{tabular}{|
		>{\fontsize{8}{8}\selectfont\RaggedRight\arraybackslash}p{0.27\textwidth}|
		>{\fontsize{8}{8}\selectfont\RaggedRight\arraybackslash}p{0.22\textwidth}|
		>{\fontsize{8}{8}\selectfont\RaggedRight\arraybackslash}p{0.45\textwidth}|
	}

\hline
\rowcolor{gray!25}
\textbf{Research question} & \textbf{Observed result} & \textbf{Interpretation} \\
\hline
\textbf{RQ1:} How do reconstruction error and the validation-derived global threshold characterize anomalous ICU windows?
& 156/13,353 global candidates (1.17\%)
& Small high-error tail; not labeled event detection. \\
\hline
\textbf{RQ2:} How does patient-specific thresholding change anomaly decisions relative to the global threshold?
& 134 personalized; 113 shared; 43 global-only; 21 personalized-only (64 changed)
& Candidate membership changes; neural model and scores remain fixed.  43 windows reconstruction errors exceed the global threshold but not the patient-specific threshold. 21 windows reconstruction errors exceed the patient-specific threshold but not the global threshold.\\
\hline
\textbf{RQ3:} How do atomic and higher-order rules and temporal reasoning characterize neural candidates?
& 134/134 atomic; 128/134 SP; 57 episodes (39 persistent); 112/116 qualified windows; 38/39 qualified persistent episodes; 111/112 qualified with SP
& Pattern matching is contextual; event qualification was retrospective and non-diagnostic. \\
\hline
\textbf{RQ4:} How closely do IG physiological-feature attributions align with independent symbolic evidence?
& Rank-1: 129/134 (96.27\%); Top-3: 134/134 (100\%)
& Feature-level explanatory consistency, not physiological causality. \\
\hline
\textbf{RQ5:} How does the framework integrate neural, patient, symbolic, temporal, and attribution evidence into traceable explanations?
& 134 candidate reports; 57 episode reports
& Structural explanation coverage; clinician usefulness not assessed. \\
\hline
\end{tabular}
\vspace{-12pt}
\end{table*}

%% file: tables/controlled_pipeline.tex
\begin{table}[t]
	\centering
	\caption{Controlled physiological evaluation:
		4,668 interventions and 389 matched controls.}
	\label{tab:controlled_pipeline}
	\footnotesize
	\setlength{\tabcolsep}{3pt}
	\renewcommand{\arraystretch}{1.06}
	\begin{tabular}{|
			>{\fontsize{8}{9}\selectfont\RaggedRight\arraybackslash}p{0.30\textwidth}|
			>{\fontsize{8}{9}\selectfont\RaggedRight\arraybackslash}p{0.15\textwidth}|
		}
	\hline
	\rowcolor{gray!25}
	\textbf{Evaluation measure} & \textbf{Result} \\
	\hline
	Positive reconstruction-score response
	& 4,368/4,668 (93.57\%) \\
	\hline
	Global neural selection (scenario recall)
	& 74/4,668 (1.59\%) \\
	\hline
	Personalized neural selection (scenario recall)
	& 73/4,668 (1.56\%) \\
	\hline
	Scenario-label precision, global/personalized
	& 93.67\% / 93.59\% \\
	\hline
	Atomic-rule specification agreement
	& 4,668/4,668 (100\%) \\
	\hline
	Temporal-policy specification agreement
	& 4,668/4,668 (100\%) \\
	\hline
	IG target/group in Top-3
	& 3,515/4,668 (75.30\%) \\
	\hline
	Response-level cross-layer alignment
	& 3,319/4,668 (71.10\%) \\
	\hline
	SP01--SP07 support, all scenarios
	& 3,749/4,668 (80.31\%) \\
	\hline
	SP01--SP07 support, personalized-selected
	& 67/73 (91.78\%) \\
	\hline
\end{tabular}

\vspace{-12pt}
\end{table}

%% file: sections/conclusion.tex
\section{Conclusion}
\label{sec:conclusion}

This paper presented a neuro-symbolic temporal reasoning framework for interpreting anomalies in multivariate healthcare time series. The framework integrates BiLSTM autoencoder-based anomaly detection, patient-specific baseline personalization, physiological reasoning, explicit temporal policies, and neural feature attribution into a traceable analytical process. Evaluation using MIMIC-IV data demonstrated the framework's ability to characterize neural anomaly candidates through complementary physiological, temporal, and explanatory evidence while preserving their distinct computational roles. Controlled physiological experiments further demonstrated the importance of distinguishing neural response, threshold-based candidate detection, and symbolic temporal recognition. Although most controlled events increased reconstruction error, few exceeded the conservative neural threshold, highlighting a limitation of end-to-end event detection. Future work will focus on improving candidate-selection sensitivity, validating medical event identification against clinician-adjudicated references, evaluating framework robustness, clinical applicability, and bedside MIoT edge deployment, including inference latency, memory usage, energy consumption, and operation under intermittent connectivity.